\documentclass[conference]{IEEEtran}
\usepackage{graphicx,amsmath,booktabs,url}

\title{Self-Supervised Dynamic Sparse Training of Restricted Boltzmann Machines for Weather Radar Image Reconstruction}
\author{\IEEEauthorblockN{João Paulo Papa, Clayton Reginaldo Pereira, and Kelton Augusto Pontara da Costa}
\IEEEauthorblockA{São Paulo State University (UNESP), Bauru, Brazil\\
\textnormal{\texttt{\{joao.papa,clayton.reginaldo,kelton.costa\}@unesp.br}}}}
\begin{document}
\maketitle

\begin{abstract}
We investigate how a fixed connection budget affects reconstructing missing blocks in rendered weather radar images. In spatially guided dynamic sparse training (SG-DST), a Gaussian--Bernoulli restricted Boltzmann machine (GRBM) favors nearby pixels both when sampling its initial connections and when replacing weak ones. We distinguish the effect of spatial weighting from rewiring by comparing matched models on images from Bauru, Brazil. Validation spans four sparsity levels. On 622 held-out frames, distance weighting at 95\% sparsity reduced visible root mean squared error (RMSE) by 2.73\% relative to unweighted growth but increased global RMSE by 0.72\%. At 99\%, SG-DST reduced visible RMSE by 15.56\% relative to a fixed spatial mask and performed similarly to unweighted growth. Iterative interpolation remains a strong baseline. We report errors separately for visible and transparent targets because background pixels dominate the aggregate score.
\end{abstract}
\begin{IEEEkeywords}
Weather radar, Restricted Boltzmann machines, Dynamic sparse training, Self-supervised learning
\end{IEEEkeywords}

\section{Introduction}
\label{s.introduction}

When intense rainfall develops over a fast-responding catchment, emergency services may have only minutes to issue a flash flood warning. Short-term rainfall forecasts can extend the lead time available for action~\cite{lovat}. Successive weather radar images reveal where precipitation is forming, how it moves, and whether it is intensifying. These observations underpin precipitation nowcasting methods ranging from convolutional recurrent networks~\cite{shi} to generative models~\cite{ravuri} and systems designed specifically to predict extreme rainfall~\cite{nowcast}.

The sequence available to a forecaster can contain gaps. Instrument malfunctions can interrupt data acquisition, while terrain or buildings can block the radar beam and leave sectors of a scan unobserved~\cite{geiss,gong}. When a gap cuts across a narrow band of precipitation, treating the missing region as clear sky can split a continuous echo in two. Extending the echo too far can instead introduce apparent precipitation where none was observed. Both errors matter when reconstructing an image for subsequent analysis.

This distinction matters most in some weather radar databases. A small increase in background error can therefore outweigh a substantial improvement on visible targets. We therefore evaluate reconstruction by withholding contiguous blocks of known pixels. This provides targets without manual labels and lets us score both error types separately. We do not assess downstream forecast skill.

Restricted Boltzmann Machines (RBMs)~\cite{Smolensky1986,Hinton2002} have been widely used in past years for image reconstruction without specific priors, i.e., data labels or annotations. Given a fixed number of visible neurons, the number of connections grows linearly with the number of hidden neurons. However, high-resolution images raise concerns about the connection budget and training time. Sparse models reduce the burden during learning and help avoid overfitting, since they have fewer parameters to train and a more limited space of learnable functions.

In a sparse Gaussian--Bernoulli restricted Boltzmann machine (GRBM), each hidden unit can initially connect to nearby pixels. Replacing weak connections solely by gradient magnitude may disperse this receptive field. Yet a strictly local field may fall entirely inside a gap. We therefore ask \textbf{how the connection budget affects the benefits of rewiring and favoring nearby pixels after spatial initialization}.

This paper proposes Spatially Guided Dynamic Sparse Training (SG-DST), and we make three contributions:
\begin{itemize}
\item We combine a generative GRBM update with a masked reconstruction objective and use the latter to rank inactive connections by both gradient magnitude and spatial proximity.
\item We separate initialization, gradient choice, and distance weighting through matched comparisons that retain the same number of active weights.
\item We report how connectivity changes over training and relate these changes to errors on visible and transparent targets, including comparisons with two interpolation rules.
\end{itemize}

\section{Related Work}
\label{s.related_works}

\subsection{Reconstructing missing radar observations}
Geiss and Hardin~\cite{geiss} compared learned and conventional methods for radar inpainting, and Gong et al.~\cite{gong} examined deep learning for completing missing radar observations, including gaps associated with beam blockage. More recently, Zhang et al.~\cite{cidm} introduced a diffusion model that incorporates domain knowledge into reconstruction. Finally, Pires et al.~\cite{pires} investigated radar super-resolution with a convolutional recurrent mixer. Our task preserves the native grid. A separate observation mask distinguishes an available transparent pixel from a withheld one.

\subsection{Self-supervision and energy-based reconstruction}
Masked autoencoders use missing image content to construct a learning signal~\cite{mae}. In self-supervised denoising, interpreting a prediction as a clean signal also depends on assumptions about the measurement noise~\cite{noise}. We use synthetic gaps to avoid relying on a noise model for a rendered radar product. Our estimator repeatedly updates the missing entries while holding the available ones fixed.

Contrastive divergence (CD) provides a short-chain approximation to the generative learning update~\cite{cd}. Liao et al.~\cite{grbm} examined the training and sampling behavior of GRBMs for continuous observations. Our implementation uses unit conditional variance and a single Gibbs step. The auxiliary reconstruction objective differentiates through a separate deterministic inference path. This separation lets us compare candidate gradients without changing how we train active weights.

\subsection{Learning the connectivity pattern}
Sparse evolutionary training replaces connections over the course of learning~\cite{set}. RigL~\cite{rigl} ranks potential additions using gradient information while retaining a fixed connection budget. OPF-RigL~\cite{opf} uses regions found by an optimum-path forest to initialize sparse RBMs before subsequent rewiring. Together, these methods suggest that the initial topology and its later evolution deserve separate controls.

\section{Theoretical Background}
\label{s.theoretical_background}

Let $\mathbf{x}\in\mathbf{R}^D$ denote a standardized image patch and $\mathbf{h}\in\{0,1\}^K$ its hidden variables. Let $W\in\mathbf{R}^{D\times K}$ be the weight matrix between the visible and hidden layers of an RBM, and let $S\in\{0,1\}^{D\times K}$ be a binary matrix that selects active weights. We define $U=W\odot S$, where $\odot$ denotes elementwise multiplication. Considering the visible and hidden biases $\mathbf b$ and $\mathbf c$, respectively, the energy is computed as follows:

\begin{equation}
 E(\mathbf x,\mathbf h)=\tfrac12\|\mathbf x-\mathbf b\|_2^2
 -\mathbf c^\top\mathbf h-\mathbf x^\top U\mathbf h.
\end{equation}
The joint probability is proportional to $\exp(-E)$. Conditional independence within each layer gives us

\begin{align}
 p(h_j=1\mid\mathbf x)&=\sigma(c_j+U_{:j}^\top\mathbf x),\\
 p(\mathbf x\mid\mathbf h)&=\mathcal N(\mathbf b+U\mathbf h,I),
\end{align}
where $\sigma$ is the logistic sigmoid. Define $q(\mathbf x)=\sigma(\mathbf c+U^\top\mathbf x)$. For CD-1, we draw a binary hidden state given the complete training patch and then draw a Gaussian visible sample $\mathbf x^-$. The weight update direction averaged over a batch of size $N$ is given by:
\begin{equation}
 G_{\rm CD}=\frac1N\sum_{n=1}^{N}
 [\mathbf x_n q(\mathbf x_n)^\top-
 \mathbf x^-_n q(\mathbf x^-_n)^\top].
\end{equation}
The full training patch is available to this generative update. The conditional prediction used for scoring has access only to the observed portion of a validation patch.

\section{Proposed Approach}
\label{s.proposed_approach}

\subsection{Masked Conditional Reconstruction}
We distinguish the observation mask $\mathbf m$ from the connectivity mask $S$. An entry $m_i=1$ indicates a withheld component. All four channels at a pixel share the same mask value. The initial state $\mathbf v^0=(1-\mathbf m)\odot\mathbf x$ replaces missing components by their training means in the original scale. For $t=0,1,2$ we compute

\begin{equation}
\mathbf v^{t+1}=(1-\mathbf m)\odot\mathbf x+
\mathbf m\odot[\mathbf b+Uq(\mathbf v^t)].
\end{equation}
Each step restores the observed entries exactly. These three mean-field iterations approximate conditional reconstruction without sampling at inference time. The auxiliary loss is computed as follows:
\begin{equation}
 L_H=\frac{1}{2N}\sum_{n=1}^N
 \|\mathbf m_n\odot(\mathbf v_n^3-\mathbf x_n)\|_2^2 .
\end{equation}
We sum over withheld image components and average over patches. This convention matters because the relative scale of CD and reconstruction updates depends on the mask size.

Let $G_H=\partial L_H/\partial U$. All models update their active weights as follows:
\begin{equation}
 U\leftarrow U+\eta S\odot(G_{\rm CD}-G_H).
\end{equation}
The bias updates combine the corresponding CD differences and negative loss gradients. We differentiate with respect to the effective matrix $U$ before masking the update. Differentiating only with respect to $W$ through $W\odot S$ would erase the candidate gradients at inactive positions.

\subsection{Spatial initialization}
The $16\times16$ grid, i.e., the image patch, provides one center $\mathbf c_j$ per hidden unit, $j\in\{1,\ldots,K\}$. All channels of a pixel share its coordinate $\mathbf p_i$. We define the distance $d_{ij}=\|\mathbf p_i-\mathbf c_j\|_2$ in pixels and the spatial weight by
\begin{equation}
 P_{ij}=\exp[-d_{ij}^2/(2\tau^2)] .
\end{equation}
We draw $B$ distinct edges without replacement from the full set of candidate pairs using weights $P_{ij}$. The budget applies to the whole layer. Individual hidden units can therefore have different degrees, especially near patch boundaries. The uniform control samples $B$ edges with equal weights. Initial nonzero weights follow a zero-mean Gaussian with standard deviation 0.01.

\subsection{Spatially guided dynamic sparse training}
At a rewiring step, SG-DST ranks each previously inactive edge by
\begin{equation}
 A_{ij}=|(G_H)_{ij}|\,[\alpha+(1-\alpha)P_{ij}].
\end{equation}
We use $\tau=3$ pixels and $\alpha=0.2$ in all experiments. At the center, the multiplier is one. At a distance of six pixels, it is approximately 0.308. Thus, an edge six pixels away can outrank a central candidate if its gradient magnitude is more than 3.25 times larger.

\begin{figure*}[t]
\centering\includegraphics[width=.9\textwidth]{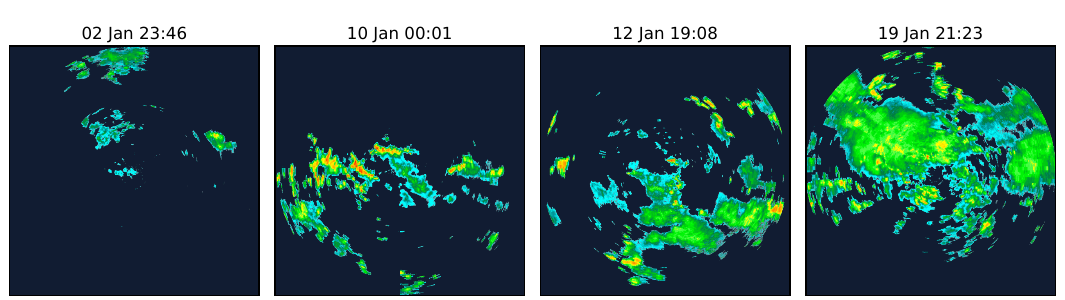}
\caption{Bauru CAPPI images from the IPMet/UNESP training sample~\cite{data}, January 2024. Labels give the acquisition date and time. Each panel shows the full $640\times640$ grid in the original color palette over a dark background.}
\label{fig:frames}
\end{figure*}

We select the $k$ largest candidate scores among edges that were inactive before pruning. We remove the $k$ smallest active weights by magnitude and initialize the new weights at zero. Selecting from the original inactive set prevents immediate reselection of a pruned edge. The resulting mask has exactly $B$ active entries. We track the mean distance as follows:
\begin{equation}
 \bar d(S)=B^{-1}\sum_{ij}S_{ij}d_{ij}.
\end{equation}
This structural statistic weights all active connections equally. It does not measure their individual influence on a prediction.

\subsection{Identifying the effect of each choice}
With $\alpha=1$, the growth score reduces to $|(G_H)_{ij}|$. We call this variant Spatial-Masked. Its comparison with SG-DST isolates distance weighting. Spatial-RigL instead uses $|(G_{\rm CD}-G_H)_{ij}|$ with the same spatial initialization. Spatial-Static never rewires. Comparing Spatial-Static with SG-DST tests whether the complete dynamic rule adds value once the initial mask already favors nearby pixels.

\section{Experimental Protocol}
\subsection{Data and sampling}

We audited 4,014 PNG files in the IPMet repository~\cite{data}, revision \texttt{18d2573}. Each file encodes a $640\times640$ RGBA image. The metadata identify the Bauru radar, the ZH moment, and a constant altitude plan position indicator (CAPPI) at 3.5 km. Volume timestamps span December 31, 2023, to January 31, 2024. We found $4,011$ distinct timestamps and 4,013 distinct decoded arrays. We excluded all six files sharing a timestamp with another file\footnote{The source code is publicly available at our GitHub repository \url{https://github.com/jppbsi/saci2027-radar-rbm}.}.

We sampled 128 frames through January 19 for training and 64 from January 21--24 for validation, spacing indices evenly in each period. We held out all 622 eligible frames from January 26--31. January 20 and 25 separate the partitions. None share a decoded image, although weather systems could span a boundary.

Figure~\ref{fig:frames} shows the training frame with the largest visible fraction on each of four selected dates. The training sample also includes nearly empty frames. From each frame we draw 32 of 1,600 disjoint patches uniformly without replacement, yielding 4,096 training, 2,048 validation and 19,904 test patches. Premultiplication suppresses arbitrary color at zero opacity. We subtract per-variable training means and divide by a common training standard deviation.

\subsection{Training and controls}
Each patch contains $D=1,024$ variables. We hide one $8\times8$ block, choosing its upper-left corner uniformly among 81 positions. We redraw training masks at each presentation. Validation masks are fixed across all models. We use 256 hidden units, batches of 128, a learning rate of 0.001, and 100 epochs. Our main ablation uses 90\% sparsity. We also evaluate six sparse variants at 80, 95, and 99\% sparsity. The four budgets, in increasing order of sparsity, are 52,429, 26,214, 13,107, and 2,621 active weights out of 262,144. Every 16 batches, except in the final epoch, dynamic variants replace 1\% of the budget, rounded to the nearest integer. All learned models use seeds 43, 44, and 45, with matched patch order and masks. We report the final epoch and do not select a separate checkpoint for each method.

The dense control uses every edge. Static, RigL, and Masked use uniform initialization and, respectively, fixed connections, combined-gradient growth, and masked-gradient growth. The RigL variants adapt Evci et al.~\cite{rigl} 's growth principle to the combined GRBM update. The implementation uses dense masked tensors, so active weight count alone does not yield runtime or memory savings.

The zero-filling predictor basically fills all pixels within the masked region with zero values. Local averaging uses observed neighbors in a $3\times3$ window and returns zero if none are available. Iterative interpolation repeats this operation, filling pixels only when a known neighbor exists and keeping assigned values fixed. This procedure reaches the center of the missing block even when a single pass cannot.

\subsection{Error decomposition}
After reversing standardization and clipping to $[0,1]$, we compute RMSE over all four channels at withheld pixels. We separately evaluate targets with positive original alpha (visible) and zero alpha (transparent). With visible fraction $\rho$, the three errors satisfy
\begin{equation}
 E_{\rm all}^2=\rho E_{\rm vis}^2+(1-\rho)E_{\rm tr}^2 .
\label{decomp}
\end{equation}
The visible fraction $\rho$ is fixed within each split. It is 6.61\% for masked validation targets and 4.56\% for test targets. Neither value measures precipitation coverage.

\begin{figure*}[t]
\centering\includegraphics[width=.68\textwidth]{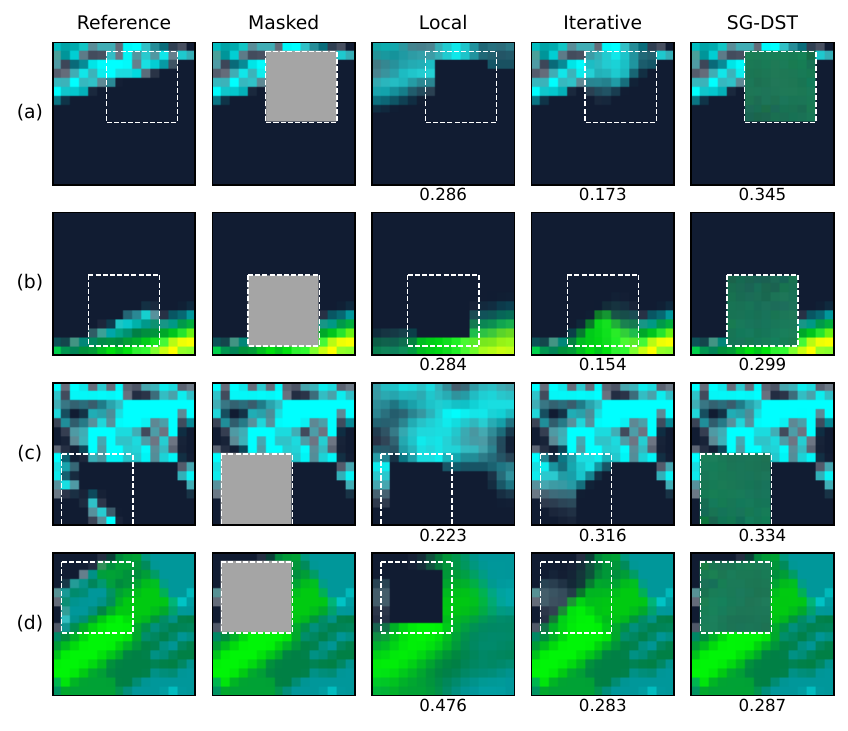}
\caption{Four validation patches from IPMet/UNESP~\cite{data}. Each row shows the same $16\times16$ patch before masking, with the $8\times8$ gap in gray, and after reconstruction. Dashed borders mark the withheld pixels. Numbers below each reconstruction give patch RMSE on those pixels in premultiplied RGBA space. Colors are shown over the same dark background as in Fig.~\ref{fig:frames}. SG-DST predictions at 90\% sparsity come from a separate CPU run with seed 43 at epoch 100.}
\label{fig:patch}
\end{figure*}

\section{Results and Discussion}
\label{s.results}

This section presents the results and discusses several topics, including connection budget and temporal holdout.\newline

\noindent\textbf{What does spatial initialization contribute?}
Table~\ref{tab:main} shows that changing only the initial mask of the static GRBM reduced visible RMSE from 0.394025 to 0.368273, a 6.54\% reduction\footnote{All, Visible, and Transparent denote the RMSE computed over all masked pixels, those with positive original alpha values, and those with zero original alpha values, respectively.}. The spatial model also had the lowest overall error among the GRBMs. The corresponding change in the RigL variants reduced visible error from 0.392415 to 0.374224. These comparisons suggest that the initial arrangement of the connections is an important part of the observed gain. At 90\% sparsity, SG-DST reduced visible RMSE by 3.43\% relative to the dense model but increased background error.\newline

\begin{table}[htb]
\caption{Validation RMSE at epoch 100. Sparse models use 90\% sparsity. Learned models are averaged over three seeds. Bold identifies the minimum in each group.}
\label{tab:main}
\centering\footnotesize
\begin{tabular}{lrrr}
\toprule
Method & All & Visible & Transparent\\\midrule
Zero-filling & .172039 & .668957 & \textbf{.000000}\\
Local average & .137967 & .534218 & .013067\\
Iterative interpolation & \textbf{.070196} & \textbf{.233509} & .037613\\\midrule
Dense & .128589 & .381333 & .086063\\
Static & .128871 & .394025 & \textbf{.082390}\\
RigL & .128760 & .392415 & .082748\\
Masked & .128728 & .392654 & .082615\\
Spatial-Static & \textbf{.128130} & .368273 & .089301\\
Spatial-RigL & .128450 & .374224 & .088030\\
Spatial-Masked & .128416 & .376484 & .087292\\
SG-DST (proposed) & .128781 & \textbf{.368237} & .090308\\\bottomrule
\end{tabular}
\end{table}

\noindent\textbf{What changes when growth favors nearby pixels?}
Table~\ref{tab:pairs} pairs the two variants that differ only in the spatial multiplier. Distance weighting reduced visible RMSE for all three seeds. The mean reduction was 2.19\%, while transparent RMSE increased by 3.46\%. The latter change affected 93.39\% of the withheld pixels. Equation~(\ref{decomp}) explains why the overall error increased by 0.28\% despite the improvement on visible targets.

\begin{table}[t]
\caption{Paired ablation of distance weighting at 90\% sparsity. Visible RMSE and mean edge distance in pixels at epoch 100.}
\label{tab:pairs}
\centering\footnotesize
\begin{tabular}{lrrrr}
\toprule
&\multicolumn{2}{c}{Visible RMSE}&\multicolumn{2}{c}{Mean distance}\\
\cmidrule(lr){2-3}\cmidrule(lr){4-5}
Seed & Unweighted & SG-DST & Unweighted & SG-DST\\\midrule
43 & .376214 & .368471 & 4.506 & 3.529\\
44 & .376896 & .367559 & 4.518 & 3.661\\
45 & .376341 & .368683 & 4.383 & 3.540\\\midrule
Mean & .376484 & .368237 & 4.469 & 3.577\\
Sample SD & .000363 & .000597 & .075 & .073\\\bottomrule
\end{tabular}
\end{table}

\begin{figure*}[t]
\centering\includegraphics[width=.88\textwidth]{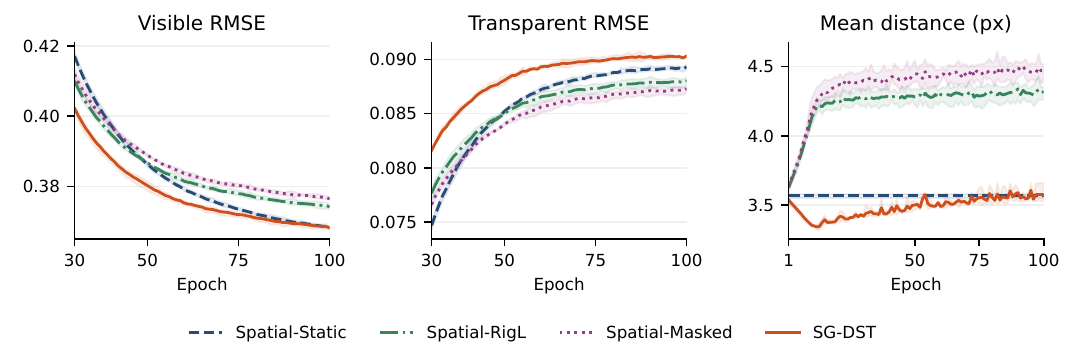}
\caption{Spatially initialized models at 90\% sparsity on the same validation gaps. Lines show means and bands span the three seeds. The error panels start at epoch 30 to reveal late differences. The distance panel covers the full run. SG-DST keeps connections close to their assigned centers while Spatial-Masked gradually expands its neighborhoods.}
\label{curves}
\end{figure*}

By epoch 10, mean distance reached 4.18 pixels for Spatial-Masked and 3.36 for SG-DST (Fig.~\ref{curves}). At epoch 100, weighting kept edges approximately 20\% shorter on average. The mean distance for SG-DST (3.58 pixels) remained close to that for Spatial-Static (3.57).\newline

\noindent\textbf{Does rewiring improve on a fixed spatial mask?}
At 90\% sparsity, SG-DST and Spatial-Static reached visible RMSEs of 0.40229 and 0.41716 at epoch 30. Their gap narrowed to 0.000036 by epoch 100, below either model's across-seed standard deviation. Spatial-Static had lower global error in all three runs.\newline

\noindent\textbf{When does the connection budget matter?}
Table~\ref{budgets} separates two effects. First, the difference between fixed and adaptive spatial masks widened as the number of edges fell. SG-DST and Spatial-Static differed by less than 0.0001 in visible RMSE at 80 and 90\% sparsity. At 99\%, SG-DST reduced visible RMSE from 0.585900 to 0.495996 and global RMSE from 0.154326 to 0.140766. All four dynamic variants outperformed both fixed masks on visible targets at this budget.

\begin{table}[htb]
\caption{Mean visible RMSE at epoch 100 on identical validation masks. Bold indicates the lowest mean among the six variants at each sparsity. The 90\% column repeats Table~\ref{tab:main}.}
\label{budgets}
\centering\footnotesize
\begin{tabular}{lrrrr}
\toprule
Method & 80\% & 90\% & 95\% & 99\%\\\midrule
Static & .391968 & .394025 & .413804 & .601109\\
RigL & .391357 & .392415 & .406906 & .504623\\
Spatial-Static & .367173 & .368273 & .388224 & .585900\\
Spatial-RigL & .371425 & .374224 & .391118 & .498376\\
Spatial-Masked & .373322 & .376484 & .393581 & \textbf{.495531}\\
SG-DST (proposed) & \textbf{.367100} & \textbf{.368237} & \textbf{.381393} & .495996\\
\bottomrule
\end{tabular}
\end{table}

Second, the contribution of the distance multiplier peaked at 95\% sparsity. Relative to Spatial-Masked, it reduced visible RMSE by 1.67, 2.19 and 3.10\% at 80, 90 and 95\% sparsity, respectively. Each reduction held for all three seeds. At 95\%, transparent RMSE rose from 0.08160 to 0.08664, increasing global RMSE from 0.12831 to 0.12896.

At 99\%, SG-DST retained fewer connections than Spatial-Masked (3.14 versus 5.10 pixels) but had slightly higher visible RMSE in two of three runs. Their mean difference (0.000465) was smaller than either sample standard deviation.\newline

\noindent\textbf{Why the interpolation control matters}
Figure~\ref{fig:patch} shows four patches selected by target opacity before scoring. In (a)--(c), SG-DST assigns nearly uniform color to parts of the transparent background. In (d), 60 of 64 withheld pixels are visible. Here SG-DST approaches iterative interpolation in RMSE (0.287 versus 0.283) despite losing local contrast.\newline

\noindent\textbf{Can a learned residual improve interpolation?}
We used the standardized iterative estimate $\mathbf u$ as input to a second experiment. At withheld entries, we predicted
\begin{equation}
\hat{\mathbf x}=\mathbf u+R[\sigma(U^\top\mathbf u+\mathbf c)-\sigma(\mathbf c)].
\end{equation}
The zero-initialized decoder $R$ shares $ U$'s mask, doubling the weight count per edge. CD-1 still trains the GRBM. The masked loss trains the correction through both matrices. For dynamic models, we use the Euclidean norm of each weight pair for pruning and the corresponding paired update norm for growth, retaining each variant's gradient choice and spatial rule.

\begin{table}[t]
\caption{Validation RMSE after residual correction. Means over three seeds at epoch 100. Sparse models use 90\% sparsity.}
\label{residual}
\centering\footnotesize
\begin{tabular}{lrrr}
\toprule
Correction & All & Visible & Transparent\\\midrule
None (interpolation) & .0701962 & .233509 & .037613\\
Dense & \textbf{.0700832} & .233738 & \textbf{.037285}\\
RigL & .0701879 & \textbf{.233463} & .037617\\
Spatial-Static & .0701832 & .233558 & .037566\\
Spatial-Masked & .0701830 & .233561 & .037564\\
SG-DST & .0701820 & .233573 & .037556\\\bottomrule
\end{tabular}
\end{table}

All 15 runs reduced validation RMSE relative to interpolation alone (Table~\ref{residual}). The largest mean reduction was 0.161\% with the dense model. SG-DST reduced global RMSE by 0.020\% but increased visible RMSE by 0.028\%. Only RigL improved mean visible RMSE (0.019\%).\newline

\noindent\textbf{Temporal holdout}
We selected the two highest sparsity levels after validation to check the effects of weighting and rewiring. We retrained the three direct spatial variants on CPU for 100 epochs using the original training sample and seeds. We froze all 18 models before scoring them on the same test gaps (mask seed 17). We pooled squared errors over targets before taking the square root for each run. We evaluated residual models only on the validation set.

\begin{table}[t]
\caption{Test RMSE on January 26--31. Learned rows are means over three seeds. Spatial-Masked uses unweighted growth.}
\label{test}
\centering\footnotesize
\begin{tabular}{lrrrr}
\toprule
Method & Sparsity & All & Visible & Transparent\\\midrule
Zero-filling & --- & .14172 & .66342 & .00000\\
Local average & --- & .11404 & .53158 & .01073\\
Iterative & --- & .06053 & .24740 & .03021\\
\midrule
SG-DST & 95\% & .10664 & .38477 & .06954\\
Spatial-Masked & 95\% & .10587 & .39558 & .06529\\
Spatial-Static & 95\% & .10586 & .39199 & .06629\\
\midrule
SG-DST & 99\% & .11607 & .49215 & .05035\\
Spatial-Masked & 99\% & .11571 & .49184 & .04960\\
Spatial-Static & 99\% & .12865 & .58287 & .03312\\
\bottomrule
\end{tabular}
\end{table}
At 95\% sparsity, SG-DST reduced visible RMSE relative to Spatial-Masked in all three seeds (Table~\ref{test}). The reduction in the daily mean ranged from 2.28 to 2.89\% across the six dates. January 31 supplied 48.2\% of visible test targets, so this consistency matters. Transparent RMSE rose by 6.52\%, increasing global error by 0.72\%. At 99\%, SG-DST reduced visible and global RMSE by 15.56 and 9.78\% relative to Spatial-Static. Its visible RMSE exceeded Spatial-Masked by only 0.00031. Iterative interpolation had the lowest global and visible errors.
The six test days come from one radar. The seeds capture training variation, not uncertainty across storms. Without a verified reflectivity conversion, the results describe rendered images only.

\section{Conclusion}
At 95\% sparsity, distance weighting reduced test RMSE on visible pixels by 2.73\% relative to unweighted growth, at the cost of a 0.72\% increase in global RMSE. At 99\%, SG-DST reduced visible RMSE by 15.56\% relative to a fixed spatial mask but performed similarly to unweighted growth. Iterative interpolation remained more accurate than all direct GRBMs.\newline

\noindent\textbf{Take-home message.} The value of rewiring depends on the connection budget. At 90\% sparsity, a fixed spatial mask nearly matched SG-DST on visible validation targets. At 99\%, the main benefit came from replacing connections, with no consistent gain from favoring nearby pixels.

\section*{Acknowledgments}
The authors are grateful to the São Paulo State Research Foundation (FAPESP) for grants CDI-2 \mbox{2023/14427-8}, CePEX \mbox{2025/07171-2}, RICAS \mbox{2026/28830-7}, and \mbox{2024/22853-0}. They also thank the Brazilian National Council for Scientific and Technological Development (CNPq) for grant \mbox{308529/2021-9} and Petrobras for grants \mbox{2023/00466-1} and \mbox{2025/00607-0}.

\end{document}